\documentclass[runningheads,a4paper]{llncs}
\usepackage[T1]{fontenc}
\usepackage{newtxtext}
\usepackage[varvw]{newtxmath}
\usepackage{graphicx,booktabs,amsmath,array}
\usepackage{placeins}
\usepackage{xurl}
\usepackage{xcolor}
\usepackage[hidelinks]{hyperref}
\hypersetup{pdftitle={From Process Logs to Overload Decisions: Modeling and Controlled Stress Probing},pdfauthor={Ilia Karpov, Artem Voytetskiy, Vadim Ayuyev},pdfsubject={Empirical paper},pdfkeywords={Information systems engineering; Business process simulation; Overload response; Intervention planning; Controlled stress probing}}

\begin{document}
\title{From Process Logs to Overload Decisions: Modeling and Controlled Stress Probing}
\titlerunning{Process Logs and Overload Decisions}
\author{Ilia Karpov\inst{1}\inst{2} \and Artem Voytetskiy\inst{2} \and Vadim Ayuyev\inst{3}}
\authorrunning{Karpov, Voytetskiy, Ayuyev}
\institute{HSE University, Moscow, Russia \email{karpovilia@gmail.com} \and
APSolutions LLC \email{voytetskiyartem@gmail.com} \and
Independent Researcher \email{vadim.ayuyev@gmail.com}}
\maketitle
\begin{abstract}
A short surge in arriving cases can leave a process-aware information system congested long after arrivals return to normal: queues delay service, and repeated work adds load. Operators must choose both an intervention and a condition for activating it, often using logs collected under ordinary conditions. We study a preparation procedure that builds executable process models from event logs and engineer-specified assumptions, compares candidate interventions in simulation, and fixes an action and trigger before independent testing. Response cost combines accumulated unfinished-case time over the evaluation horizon with intervention charges.

In a factorial experiment with 576 independent datasets, retaining load-dependent behavior reduces mean no-action-normalized response cost by 0.0285. Supplying additional route constraints yields no detectable overall benefit. A paired experiment shows that preserving continuation decisions already announced by the runtime increases the relative value of model-selected stress observations. With these events retained, even a fixed stress-test program reduces mean future response cost by 10.1\% relative to additional ordinary observations, without a demonstrated additional benefit from model-based test selection. The extra collection cost can be recovered through repeated use in some, but not all, process configurations. A simulator calibrated from a real loan-application log also yields lower response costs after stress-data collection.

The findings show how load modeling, event-recording choices and diagnostic costs affect the preparation of overload responses.

\end{abstract}

\section{Introduction}
Under normal demand, a process-oriented information system may appear stable. After a brief surge, however, congestion can persist even when arrivals return to normal: queues slow service, and retries add more work. The team operating the system needs to determine which actions to take and when to activate them: increase the number of operations a resource can serve concurrently or reduce repeated work. Choosing requires evidence about behavior under stress, which ordinary logs may provide only sparsely.

The same backlog can arise from slow service or repeated processing, but the appropriate responses differ. Adding capacity may relieve a service bottleneck, whereas reducing returns targets the additional work itself. Routine logs may not distinguish these mechanisms. Moreover, a model can reproduce the observed traces yet place a return decision at the wrong point for simulating an intervention.

Our procedure fits an executable process model to routine logs and, when available, supplements them with controlled stress observations. It then selects an intervention and a workload-based trigger. We evaluate the resulting policy on independent future workloads and record the assumptions and evidence in a \emph{response card}. Development or staging systems are the intended setting for probes; our evaluation uses synthetic processes and a simulation calibrated from a real log.

We investigate three questions:
\begin{enumerate}
\item When do load-dependent behavior and supplied execution constraints improve overload response decisions?
\item How does retaining already announced continuation decisions affect the value of controlled stress observations?
\item When does stress-data collection pay for itself through repeated response use, and what happens in a model calibrated from a real event log?
\end{enumerate}

This work contributes to Information Systems Engineering by establishing how process models, event-recording rules and diagnostic costs affect the preparation of overload responses. Its novelty lies in isolating these engineering choices through controlled comparisons, including paired logs of the same executions. The key contributions are:
(1) an executable procedure producing an intervention, activation trigger and response card from logs and engineering assumptions;
(2) empirical findings separating load dependence and route constraints, and identifying the decision value of already announced continuations;
(3) an analysis of diagnostic payback and a real-log-calibrated evaluation. These contributions guide model assessment, logging design and investment in stress testing.

\section{Related Work}
\paragraph{Process discovery and simulation.}
Inductive Miner and PM4Py support control-flow discovery~\cite{inductive,pm4py}; SIMOD calibrates simulation models~\cite{simod}; Prosimos and AgentSimulator represent differentiated resources~\cite{prosimos,agents}. DeepSimulator combines discovered structure with timing and intercase features~\cite{deepsimulator}. Queue mining reconstructs waiting~\cite{queue}, load-dependent service models represent processing slowdown~\cite{load}, and decision mining and lifecycle-aware discovery capture routes and concurrency~\cite{decisionmining,lifecycle}. We compare how executable representations of routes, returns and resource constraints affect intervention selection under load-dependent feedback.

\paragraph{Prescriptive process monitoring.}
Simulation and reinforcement learning have been used to optimize resource allocation and activity policies~\cite{hybridpolicy,resourcepolicy,rlpolicies}. White-box prescription exposes policy filtering and ranking~\cite{whitebox}; alarm systems optimize timing~\cite{alarms}; causal and multi-objective approaches address treatment effects and competing objectives~\cite{causal,multikpi}. Our focus is on interventions that affect shared queues across concurrent cases. Congestion can slow service or increase rework, creating feedback that prolongs overload. This mechanism also appears in studies of metastable failures~\cite{metastable}. We prepare responses before sustained overload, with resource assignments and action effects supplied as engineering assumptions.

\paragraph{Decision-focused learning.}
The distinction between predictive accuracy and decision quality is central to Smart Predict-then-Optimize and decision-focused learning~\cite{spo,dflsurvey}. Rather than changing the training loss, we vary what the executable process model represents and compare the interventions selected from those models.

\paragraph{Identification and controlled stress.}
System identification and experimental design use informative excitation to support control~\cite{hjalmarsson2005,rainforth2024}; decision-aware design prioritizes observations relevant to a subsequent decision~\cite{huang2024,goboed2026}; chaos engineering probes reliability through controlled disturbances~\cite{chaos2016}. Simulation-fidelity criteria assess control flow, timing and congestion~\cite{validation}. We assess whether stress observations improve a prepared overload response under matched collection limits, and account for their collection cost. Fixed programs separate the value of stressed observations from the value of selecting them by model disagreement.

\paragraph{Utility and engineering contribution.}
\"Ozdemir et al.~\cite{rethinkingbps} assess simulated data through the performance of predictive models trained on those data. Our endpoint is the independent cost of an action and trigger selected by process simulation. The comparison holds the action menu and engineering assumptions common while varying the preparation information. Previous work provides methods for process simulation, intervention planning and informative data collection. We examine how the corresponding modeling and observation choices affect one operational task: preparing a response before sustained overload occurs.

\section{Method: Preparing and Testing an Overload Response}
\label{sec:method}
\begin{figure}[t]\centering
\includegraphics[width=\textwidth]{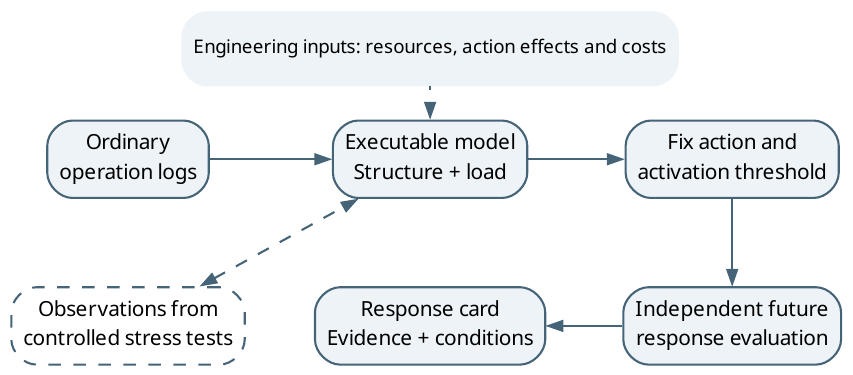}
\caption{One preparation procedure with two observation modes: ordinary logs alone, or logs augmented by controlled probes. Only pre-evaluation observations update the model. Future outcomes assess the frozen policy and document its tested conditions.}\label{fig:preparation}
\end{figure}

Figure~\ref{fig:preparation} links event logs and engineering assumptions to a prepared action and its independent evaluation. 

\subsubsection{Information requirements and engineering assumptions.}
Logs provide case attributes, lifecycle timestamps and workload measurements for estimating durations and routing. Engineers specify resource assignments, intervention effects, costs and planning workloads. Validation losses weight retained candidate models. The procedure returns an executable model and a policy, comprising an action and activation threshold, documented in a response card.

\paragraph{Preparation procedure.}
(1) Fix scope, resources, actions, costs and workloads.
(2) Extract admissible ordinary observations.
(3) Select executable structure on training traces.
(4) Fit static/load-dependent behavior.
(5) Optionally run fixed or model-selected batch probes.
(6) Refit behavior/weights on probe training/validation data.
(7) Select action/trigger, including no action.
(8) Freeze policy/assumptions; append independent outcomes afterward.
Without additional observations, preparation proceeds directly from model fitting to policy selection. Hyperparameters, thresholds, probe catalogs and tie-breaking precede future outcomes.

\subsection{Executable structure and behavioral estimation}
A model $\mathcal M=(N,\mathcal R,K,\alpha,F_D,F_R)$ specifies control flow, resource pools/capacities, activity assignments, durations and routes. It supports sequences, exclusive choices, parallel splits/joins and nested visible-body loops. Ready operations reserve input tokens and queue in arrival order; completion releases resources and produces tokens. Unfinished work $w(t)$ counts each case once, including concurrent operations.

For case attributes $x$ and load features $\ell$, duration is determined at service start $t_s$ and return behavior at decision time $t_c$:
\begin{align}
\log D_a &= f_a(x,\ell(t_s))+\epsilon_a,
\qquad \epsilon_a\sim\mathcal N(0,\sigma_a^2),\label{eq:duration}\\
P(R=1)&=\operatorname{sigmoid}(g(x,\ell(t_c))).\label{eq:return}
\end{align}
Case attributes encode class and process; load features describe queues and unfinished work. Duration is sampled once at start, and features exclude prospective returns. Feature scaling, regularization and study-specific configurations are specified in the technical protocol.

Models without load features retain attributes and finite resource limits; load-dependent models additionally condition durations and routing on congestion. Predictive component selection chooses behavioral alternatives using validation observations. All variants share the intervention planner.

Control flow is supplied with attribute-dependent route conditions or discovered from training traces, preferring greater trace precision and then fewer transitions. Compared alternatives share resource assignments, intervention sites and action effects; the factorial comparison varies structural information and load dependence separately.

\paragraph{Decision adequacy.}
Decision adequacy is measured by $E[J(\widehat\pi)]$, the independent expected cost of a policy fixed before evaluation. Models share workloads, actions and costs. Agreement on ordinary observations (observational equivalence) need not imply agreement on intervention outcomes (intervention equivalence) or preferred responses. The supplement formalizes these distinctions and illustrates how return-commitment timing affects them.

Executable models must preserve that timing: changing future return decisions cannot cancel an already committed return. The compiler normalizes loops accordingly, enforces route conditions and rejects unresolved choices with overlapping next-label sets. We do not use the generator's known structure to correct discovered models.

\subsection{Optional controlled-load observations}
Initial logs determine control flow. Additional observations refit behavior and reweight models with alternative resource assignments and load-dependent terms without rediscovering topology. Validation replay losses determine relative-fit weights, not calibrated probabilities of correctness.

A probe changes arrivals or case mix. Fixed programs are specified in advance. Model-selected programs favor probes for which models predict different observable outcomes and recommend different actions, weighted by the estimated cost of exchanging those actions~\cite{huang2024,goboed2026}. This decision-disagreement score is a heuristic, not an estimate of net diagnostic value. Models recommending the same action contribute zero even if their thresholds differ. Ties follow the prespecified probe-catalog order. The supplement specifies the score, normalization, committee and catalog.

The main comparisons select a batch from the initial committee, then refit on independent training and validation realizations. No future test outcome enters selection.

At the recording cutoff, the log retains next-activity labels and readiness times already announced by the runtime, even if the next operation is unfinished. Subsequent service durations and completion times remain unavailable. The paired comparison uses the same executions and differs only in which known routing outcomes are retained.

\subsection{Policy selection and operational objective}
A system-level policy $\pi=(a,q)$ activates action $a$ after two successive unfinished-case observations reach $q$:
\begin{equation}
\tau_q=\inf\{t_k:w(t_{k-1})\geq q\ \land\ w(t_k)\geq q\}.\label{eq:trigger}
\end{equation}
Adding one service slot allows one additional operation to run concurrently and affects future starts; rework reduction affects future return decisions. Neither changes a previously sampled duration. For horizon $H$,
\begin{equation}
J(\pi)=\int_0^H w_\pi(t)\,dt+c_a(H-\tau_q)_+.\label{eq:cost}
\end{equation}
The unfinished-work integral uses trapezoidal samples. The coefficient $c_a$ expresses the charge per active time unit in case-time equivalents; no activation incurs no charge. Scenario-specific values are given in the technical protocol. Severe overload and activation on paths without a severe no-action event are separate outcomes, not additional objective terms.

For model $m$, hypothetical workloads $\mathcal S_p$ and $L$ simulation repetitions, define
\begin{equation}
\widehat J_m(\pi)=\frac{1}{|\mathcal S_p|L}
\sum_{s\in\mathcal S_p}\sum_{l=1}^{L}J_{\widehat{\mathcal M}_m,s,l}(\pi).
\end{equation}
Single-model preparation selects $\arg\min_{\pi\in\Pi}\widehat J_m(\pi)$; committee preparation selects
\begin{equation}
\widehat\pi_\omega=\arg\min_{\pi\in\Pi}\sum_m\omega_m\widehat J_m(\pi).
\label{eq:policy}
\end{equation}
Catalog $\Pi$ includes no action and fixed thresholds (Sect.~\ref{sec:evaluation}); ties follow catalog order. Comparators share effects, costs, scenarios and paired counter-based streams. The objective measures conditional policy cost, not general reliability.

\subsection{Independent evaluation and response card}
The trigger observes current/past unfinished work; only evaluation uses matched no-action event onset for lead time. Cost, severe overload, activations, completions and terminal backlog are reported separately.

Table~\ref{tab:response_card} specifies the proposed record for engineering review. Each response card describes one prepared policy, whereas Table~\ref{tab:families} summarizes costs across independent preparations.
\begin{table}[t]\centering\small
\caption{Proposed response-card fields. One card records one prepared response; aggregate experimental results are reported separately.}\label{tab:response_card}
\begin{tabular}{@{}>{\raggedright\arraybackslash}p{.25\textwidth}@{\hspace{1em}}>{\raggedright\arraybackslash}p{.71\textwidth}@{}}\toprule
Model and inputs & Model version; event fields, attributes, workload measurements and training period. \\\addlinespace[2pt]
Prepared response & Selected action, activation threshold and observable quantity used to trigger it. \\\addlinespace[2pt]
Assumptions and scope & Resource assignments, action timing and efficacy, cost coefficients and tested load range. \\\addlinespace[2pt]
Alternatives & No action and the available fixed and model-selected responses under common assumptions. \\\addlinespace[2pt]
Independent evidence & Cost and uncertainty on future workloads; overload and activation outcomes, with the independent sample size. \\\addlinespace[2pt]
Human reassessment & Check the strongest alternative and revisit the response when resources, event fields or action effects change. \\\addlinespace[2pt]
\bottomrule\end{tabular}\end{table}

\section{Evaluation Design}
\label{sec:design}\label{sec:evaluation}
Four studies address the research questions: model-component comparisons address the first; paired event-recording comparisons the second; diagnostic-cost analysis and real-log-calibrated simulation the third. Responses are fixed before testing, and each independent dataset contributes one paired estimate. Normalized cost divides mean future policy cost by mean no-action cost on the same workloads; repeated trajectories do not increase the independent sample size.

\subsection{Load dependence and route constraints}
We test whether retaining load dependence improves action selection and whether supplied route constraints add value. Four variants combine supplied or training-discovered structure with behavior that either includes or omits load features. Supplied structure includes attribute-dependent route conditions; these conditions are not separately supplied to discovery. Resources, available actions and policy search remain common. The structural comparison therefore evaluates the incremental value of supplied route information; it does not compare discovery algorithms under identical structural information.

\begin{figure}[t]\centering
\newcommand{\processpanel}[4]{\begin{minipage}[t]{#1\linewidth}\centering
\small\textbf{#2}\enspace #3\par\smallskip
#4
\end{minipage}}
\processpanel{.48}{P1}{Parallel work and repeat}{\includegraphics[scale=.60]{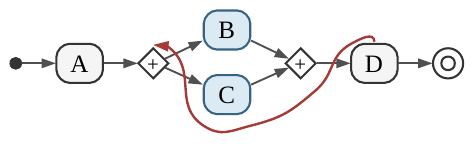}}\hfill\processpanel{.48}{P2}{Class-dependent branches}{\includegraphics[scale=.60]{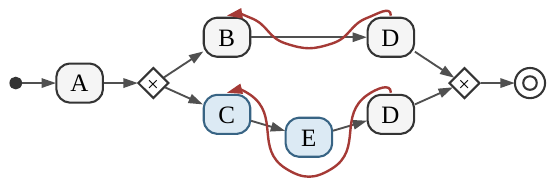}}\par\medskip
\processpanel{.48}{P3}{Nested returns}{\includegraphics[scale=.60]{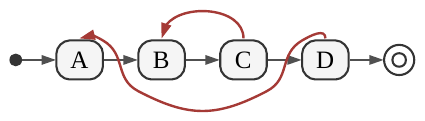}}\hfill\processpanel{.48}{P4}{Shared resources}{\includegraphics[scale=.60]{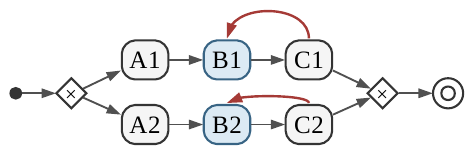}}\par\medskip
\processpanel{.42}{P5}{Late rework}{\includegraphics[scale=.58]{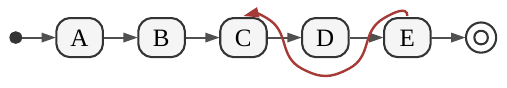}}\hfill\processpanel{.56}{P6}{Serial and parallel routes}{\includegraphics[scale=.56]{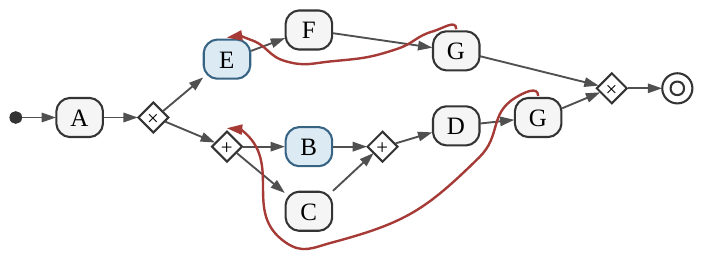}}
\caption{Process families P1--P6. Boxes denote activities; diamonds denote parallel execution ($+$) or exclusive choice ($\times$). Red arrows indicate repeated work. Blue activities share a resource pool within a panel. Repeated letters denote the same activity in different branches.}\label{fig:processes}
\end{figure}

Figure~\ref{fig:processes} shows the six process families, which vary routes, repetition and resource sharing. Each is tested when load changes neither behavior component, only durations, only return probabilities, or both. Generator feedback approaches specified limits as load increases.

The factorial study uses 576 independent training datasets, balanced across six process families and four feedback mechanisms. Each dataset contains separate training and validation observations. Generator perturbations, episode counts, thresholds, and time scales are documented in the technical protocol.

Primary contrasts measure the effects of supplied structure, retained load dependence and their interaction on policy cost, with equal weight for process/mechanism groups.

\subsection{Paired event-recording comparison}
To isolate the recording rule, we construct two logs from each execution: completed operations alone, or those operations plus next-activity decisions announced before recording ends. No future durations or completions are added. The comparison tests whether known continuations change the value of stress observations.

Under each recording rule, preparation receives additional ordinary observations, a fixed stress program, or tests selected by model decision disagreement. Comparing the fixed and selected programs distinguishes the value of stressed data from the value of the selection heuristic.

The study uses 144 independent training datasets from P3, P4 and P6, where repeated work, shared resources and service slowdown can favor different actions. Every alternative has the same candidate resource assignments and activity-queue measurements. Initial observations, probe sequences and future workloads are shared between the two recording rules.

The primary comparison collects four additional observation sessions; two sessions provide a sensitivity check. Each session has independent training and validation realizations. Arrivals and fitting-record counts are matched across acquisition strategies. The technical protocol specifies recording cutoffs and session sizes.

The recording-rule interaction compares stress-minus-ordinary costs between the two logs. Selected-versus-fixed comparisons separately assess test selection.

\subsection{Diagnostic costs and repeated policy use}
Stress-data collection temporarily increases unfinished work. Lower future response cost alone therefore does not establish a worthwhile investment. For the same 144 preparations retaining known continuations, total cost combines additional observation collection and subsequent response use:
\begin{equation}
C_{\rm total}(N)=C_{\rm preparation}+N\,E[J_{\rm future}].\label{eq:total}
\end{equation}
We evaluate $N=1,5,10,20,50$ future uses. Savings compare total cost with preparation using additional ordinary observations. Break-even is the first reuse count at which future savings exceed extra testing cost; it does not exist when future cost fails to decrease.

Both components use case-time equivalents: accumulated time in unfinished cases plus specified action charges. Common initial preparation cancels in comparisons. Monetary assessment would additionally require actual labor, computing and implementation prices; those are not estimated here. 

\subsection{Simulation calibrated from a real event log}
We calibrated a simulator from six workflow activities in the BPI Challenge 2012 loan-application log~\cite{bpi2012}, estimating duration distributions and successor probabilities, including exits, from observed executions. All intervention experiments use this simulator.

Chronological training, validation and held-out cohorts exclude outcomes beyond each cutoff. Routing uses explicitly closed applications; duration labels are purged at boundaries. Held-out outcomes do not select parameters.

Duration models use case class and a queue proxy. Ridge regression estimates their coefficients while penalizing large values; training transition frequencies determine routing probabilities. Requested loan amount defines two case classes, with the boundary fixed from training data alone.

Application-validation activities and other operations use separate resource pools. Observed concurrency supplies an effective simultaneous-service limit, not an organizational staff count. Increasing that limit and charging for it are specified scenario assumptions. 

The calibrated generator supplies 48 independent simulated training datasets. Comparators include models with and without load dependence, predictive component selection and committee preparation. The latter receives ordinary, fixed-stress or selected-stress observations with matched session and arrival counts. Common future workloads assess response cost, action agreement with the known-generator planner, and reproduction of queues, waiting and repeated work. These datasets vary response preparation under one calibration; they do not represent different organizations.

\subsection{Statistical comparisons and additional checks}
Comparisons are paired across independent training datasets. Synthetic configuration groups have equal weights; paired mean contrasts use Satterthwaite degrees of freedom. Five primary hypotheses form one Holm family: the structural effect, load effect and their interaction, plus the two recording-rule interactions for fixed and selected stress tests at four observation sessions. The two stress-versus-ordinary contrasts in the real-log-calibrated study form a separate Holm family. Contrast definitions and multiplicity rules precede independent testing.

Reported 95\% confidence intervals are marginal intervals without multiplicity adjustment. Statistical significance of primary contrasts is assessed using Holm-adjusted $p$-values, so a marginal interval can exclude zero while its adjusted test is not significant. Figure intervals, feedback- and family-specific summaries, two-session sensitivity checks and selected-versus-fixed comparisons are descriptive. Economic intervals use paired bootstrap resampling within configurations and are pointwise, not simultaneous across reuse counts.

The prespecified practical reference is a normalized-cost difference of 0.02. A significant difference from zero does not establish an improvement exceeding that reference. We fixed the sample sizes before analyzing the independent test outcomes. An additional study of 576 fresh datasets compares a common nonlinear learner under generic regularization and engineering shape penalties, including reversed assumptions, small logs and shifted future load. Its protocol, separate family of four prespecified comparisons and results are in the supplement.

\section{Results}
\subsection{Load-dependent models can select lower-cost responses}
\label{sec:e1}
Table~\ref{tab:factorial} reports the four model variants. The mean effect of retaining load dependence is $-0.0285$, with 95\% interval $[-0.0394,-0.0176]$ and Holm-adjusted $p=2.46\times10^{-6}$. The point estimate of 0.0285 exceeds the prespecified practical reference of 0.02. However, the confidence interval also includes smaller effects, so the evidence does not establish a reduction of at least 0.02.
\begin{table}[t]\centering\small
\caption{Mean normalized future cost across 576 independent datasets. Lower is better; the no-action reference is one.}\label{tab:factorial}
\begin{tabular}{@{}l@{\hspace{1.5em}}r@{\hspace{1.5em}}r@{}}\toprule
Structural information & Static behavior & Load-dependent behavior\\\midrule
Learned topology & 0.729 & 0.700 \\
Supplied constraints & 0.729 & 0.701 \\\bottomrule\end{tabular}
\end{table}

The mean constraint effect is $+0.00048$, with interval $[-0.00135,0.00230]$. The interaction with load modeling is $-0.00024$ ($[-0.00391,0.00344]$). Neither contrast is significant after multiplicity adjustment. With load dependence retained, the discovered and supplied structures led to identical evaluated policy costs in 557 of 576 comparisons. This observation is specific to the tested structures and logs; it does not make route constraints generally dispensable.

The overall mean hides a sharp difference between feedback mechanisms. Averaged over structures and process families, the descriptive cost changes are $+0.0563$ when behavior is load-independent, $+0.0786$ when only service durations respond to load, $-0.1695$ when only returns respond, and $-0.0794$ when both respond. Gains are concentrated in settings where congestion generates further repeated work. Load features are not uniformly beneficial: they can introduce estimation error when unnecessary and do not ensure improved decisions under service slowdown alone. These summaries are exploratory; their marginal intervals are reported in the supplement.

The nonlinear follow-up likewise does not establish an overall benefit of engineering penalties. Its complete ablation and reversed-assumption results are supplied in the supplement.

\subsection{Known continuations strengthen the value of stress observations}
\label{sec:e2}
For selected probes, the paired recording-rule interaction is $-0.0648$, with 95\% interval $[-0.0897,-0.0399]$ and Holm-adjusted $p=9.46\times10^{-6}$. The analogous fixed-program interaction is $-0.0297$, with interval $[-0.0593,-0.00003]$ and adjusted $p=0.149$. The fixed-program marginal interval barely excludes zero, but the joint correction does not reject its null hypothesis.

With known continuations retained, mean normalized costs are 0.595 for extra ordinary observations, 0.535 for fixed tests and 0.556 for selected tests: descriptive reductions of 10.1\% and 6.5\%.

\begin{table}[t]\centering\small
\caption{With known continuations and four additional observation sessions: mean normalized future cost, 48 independent datasets per family.}\label{tab:families}
\begin{tabular}{@{}l@{\hspace{1.2em}}r@{\hspace{1.2em}}r@{\hspace{1.2em}}r@{}}\toprule
Family & Extra ordinary & Fixed stress & Selected stress\\\midrule
P3 & 0.663 & 0.463 & 0.535 \\
P4 & 0.610 & 0.668 & 0.670 \\
P6 & 0.511 & 0.473 & 0.462 \\\bottomrule\end{tabular}
\end{table}

Table~\ref{tab:families} shows where stress observations help. Selected-minus-ordinary normalized cost is $-0.128$ in P3, $+0.060$ in P4 and $-0.048$ in P6. Excluding P3 gives $+0.0057$ across the remaining configurations. These are descriptive averages, showing that the aggregate benefit is concentrated in processes with useful information about repeated work. They are not additional significance tests.

Selected-minus-fixed cost is $+0.0212$, with descriptive interval $[-0.00568,0.0481]$. The fixed program had lower mean cost, although the selected-minus-fixed interval included zero. Identical action recommendations give zero acquisition scores in 44 of 144 preparations, invoking the predefined tie rule; model-based selection need not produce a more informative program. The paired comparison supports preserving continuation decisions already announced by the runtime. Their omission reduces the relative benefit of model-selected stress observations. The results do not show that selecting tests by model disagreement improves on the fixed program.

\subsection{Preparation effort can be recovered through reuse}
\label{sec:e3}
With four additional observation sessions, fixed and selected programs add mean collection costs of 2,521 and 3,147 case-time equivalents relative to ordinary observations. Their corresponding absolute future savings are 4,142 and 2,830 per use. At the observed mean savings, fixed stress tests recover their additional collection cost after one future use; selected tests require two.

\begin{figure}[t]\centering
\includegraphics[width=0.76\textwidth]{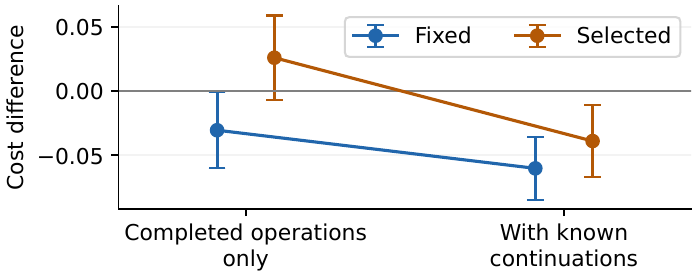}
\caption{Normalized stress-minus-ordinary cost by recording rule. Negative values favor stress tests. Bars: descriptive paired 95\% intervals; interactions use Holm correction.}\label{fig:contract}

\medskip

\includegraphics[width=\textwidth]{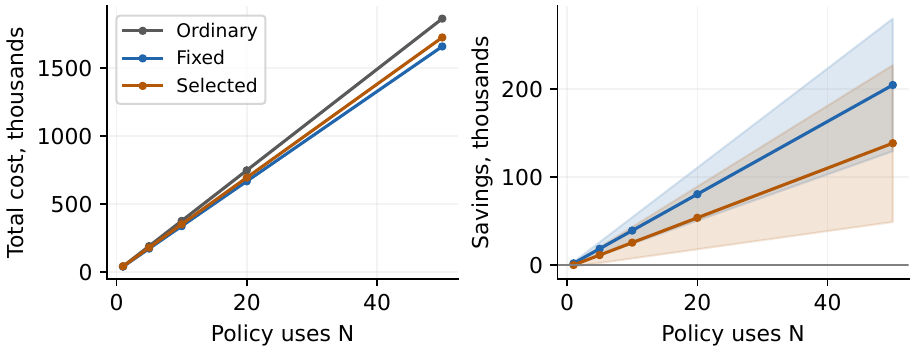}
\caption{Total cost (left) and savings relative to ordinary collection (right) after four additional sessions, in thousands of case-time equivalents. Shading: pointwise paired bootstrap 95\% intervals.}\label{fig:economics}
\end{figure}

After five uses, responses prepared with fixed tests reduce total preparation-and-use cost by 18.2 thousand case-time equivalents relative to ordinary-data preparation, with descriptive 95\% interval $[10.7,25.7]$ thousand. Responses prepared with selected tests reduce total cost by 11.0 thousand, with interval $[2.0,19.9]$ thousand. Figure~\ref{fig:economics} shows how the initial testing burden compares with savings from repeated policy use. All values are expressed in case-time equivalents and exclude organizational implementation costs.

\begin{table}[t]\centering\small
\caption{First profitable reuse of the mean and mean savings at five uses, in thousands of case-time equivalents. None means that future savings do not repay the investment.}\label{tab:payback}
\begin{tabular}{@{}l@{\hspace{1em}}r@{\hspace{1em}}r@{\hspace{1em}}r@{\hspace{1em}}r@{}}\toprule
 & \multicolumn{2}{c}{Payback $N$} & \multicolumn{2}{c}{Savings at $N=5$}\\
Group & Fixed & Selected & Fixed & Selected\\\midrule
All & 1 & 2 & 18.2 & 11.0 \\
P3 & 1 & 1 & 66.3 & 43.4 \\
P4 & None & None & -21.8 & -23.1 \\
P6 & 2 & 2 & 10.1 & 12.8 \\\bottomrule\end{tabular}
\end{table}

Mean break-even points describe aggregate recovery, not individual payback probability (Table~\ref{tab:payback}). P3 and P6 have positive mean savings; P4 does not. At $N=50$, 88 of 144 preparations (61.1\%) remain unprofitable under fixed stress testing, and 88 of 144 (61.1\%) under model-selected testing. These are separate counts; their overlap is reported in the supplement. Half of the six fixed configurations have no positive mean total savings in this range. Reuse should therefore be justified by a configuration-specific cost comparison. The study does not establish a validated advance rule for identifying profitable configurations. 

\subsection{Stress observations improve responses in a real-log-calibrated model}
\label{sec:e4}
In the BPI2012-calibrated scenario, fixed tests reduce normalized future cost from 0.914 for extra ordinary observations to 0.843; selected tests reduce it to 0.847 (Table~\ref{tab:external}). The paired differences are $-0.0713$ ($[-0.1019,-0.0407]$) and $-0.0675$ ($[-0.0966,-0.0383]$). Both have Holm-adjusted $p=4.71\times10^{-5}$. The descriptive relative reductions are 7.8\% and 7.4\%.

\begin{table}[t]\centering\small
\caption{48 independent simulated preparations conditional on one real-log calibration. Agreement concerns the action type selected by the known-calibrated-generator planner.}\label{tab:external}
\begin{tabular}{@{}l@{\hspace{1.5em}}r@{\hspace{1.5em}}r@{}}\toprule
Preparation & Normalized cost & Action agreement\\\midrule
Static & 0.895 & 68.8\% \\
Predictive selection & 0.895 & 68.8\% \\
Retained load & 0.921 & 54.2\% \\
Initial committee & 0.918 & 60.4\% \\
Extra ordinary & 0.914 & 56.2\% \\
Fixed probes & 0.843 & 95.8\% \\
Selected probes & 0.847 & 97.9\% \\\bottomrule\end{tabular}
\end{table}

Without additional observations, the retained-load model has mean normalized cost 0.921, versus 0.895 for the static model. Load features alone did not improve response selection in this scenario; stress observations reduced policy cost.

On held-out real observations, mean negative log probability of the next activity or exit is 0.855, conditional on current activity and case class. Mean absolute error in predicted log service duration is 1.144, a dimensionless logarithmic error. No acceptance threshold was specified; these errors alone do not establish adequate calibration. On independent simulated workloads, stress observations also reduce discrepancies in queue and waiting-time distributions.

\section{Engineering Implications and Limitations}
\paragraph{Decision-based model assessment.}
Fit to ordinary traces and durations does not replace independent evaluation of the selected action. Load modeling helps especially when congestion increases repeated work; additional route information often leaves policy cost unchanged. Compare admissible responses under common workloads and report cost alongside severe overload and unnecessary activations.

Strong fixed responses also matter. In an earlier diagnostic on P0, a serial process with load-dependent returns, a fixed rework-reduction response at backlog threshold 20 costs 45.3 thousand case-time equivalents, versus 57.4 thousand for retained-load planning across twelve independent training datasets. This diagnostic uses a different protocol and is not pooled with the factorial study. Paired uncertainty and raw evidence are provided in the supplement. A fixed response policy is distinct from a fixed stress-test program.

\paragraph{Recording continuation decisions.}
An event log should distinguish three states: the continuation is not yet known, the next activity has been announced, and the case has completed. Retain the announcement timestamp separately from activity start and completion. In our paired experiment, omitting announced continuations reduced the relative benefit of model-selected stress observations even though the underlying executions were unchanged.

\paragraph{Diagnostic cost and policy reuse.}
If additional preparation costs $\Delta C$ and each response use saves $s>0$ on average, total savings become positive when $Ns>\Delta C$. Aggregate cost recovery and individual payback answer different questions. Large gains in some preparations can produce a positive mean while many others remain unprofitable. Fixed testing is a practical alternative to model-selected tests; no validated advance rule identifies profitable new configurations. Organizational prices and implementation costs are needed for monetary assessment. The response card records tested loads, assumptions and conditions for reassessment.

Because BPI Challenge 2012 provides historical event logs rather than access to the operational system, the effects of alternative interventions cannot be tested directly in the source environment. We therefore use the logs to calibrate process behavior and evaluate intervention policies under controlled simulated workloads. That simulator represents a subset of the workflow and excludes calendars and external business delays. Results also depend on assumed resource assignments, intervention effects and cost coefficients. Repeated policy use assumes that these conditions remain sufficiently stable. Finally, the action catalog is deliberately small, and we did not test whether the response card improves engineers' decisions.

\section{Conclusion}
We investigated how event logs and engineer-specified assumptions can support the preparation of overload responses. Across six synthetic process families, modeling load-dependent behavior reduced average policy cost, particularly when congestion increased repeated work. Supplying additional route constraints rarely changed the evaluated policy costs.

The clearest information-system requirement emerged from the paired logging experiment: continuation decisions already known to the runtime should remain available when models are fitted from event logs. With those events recorded, stress observations improved future response decisions in some process families. Fixed testing programs had lower observed mean costs than model-selected tests, although their paired difference remained uncertain. Collection costs could be recovered through repeated use in some, but not all, configurations.

A simulator calibrated to a real loan-application log also showed lower costs after stress-data collection. Taken together, the results argue for evaluating process models through the responses they select, preserving decision-relevant events in the log, and accounting for diagnostic effort before investing in additional data collection.

\begin{credits}
\subsubsection{Artifact availability and reproducibility.}
Code, data and reproduction instructions are available in the research artifact:\\
\mbox{\href{https://github.com/karpovilia/process_discovery}{\textcolor{blue}{\nolinkurl{https://github.com/karpovilia/process_discovery}}}}.
\subsubsection{Use of generative artificial intelligence.}
Generative artificial intelligence assisted code development and language improvement. Documented simulators generated the synthetic data; numerical claims derive from saved experimental outputs processed by analysis scripts. The authors are responsible for the manuscript and research artifacts.
\subsubsection{\discintname}
The authors have no competing interests to declare that are relevant to the content of this article.
\end{credits}

\FloatBarrier
\label{maintextend}
\bibliographystyle{splncs04}
\bibliography{references}
\end{document}